\documentclass[letterpaper,10pt,conference]{ieeeconf}

\IEEEoverridecommandlockouts

\usepackage[letterpaper,margin=1in,includefoot]{geometry}

\usepackage{graphicx}
\usepackage{booktabs}
\usepackage{multirow}
\usepackage[table]{xcolor}
\usepackage{bm}
\usepackage{amsmath}
\usepackage{amssymb}
\usepackage[hidelinks]{hyperref}
\hypersetup{
  pdftitle={UA-WMP: Uncertainty-Aware World Models toward Robust Perceptive Legged Locomotion over Challenging Terrains},
  pdfauthor={Jimin Song; Yongsik Jin; Sang Jun Lee},
  pdfsubject={Preprint submitted to IEEE for possible publication},
  pdfkeywords={Legged locomotion, world models, perceptual uncertainty, reinforcement learning}
}

\title{\LARGE \bf
UA-WMP: Uncertainty-Aware World Models toward Robust Perceptive Legged Locomotion over Challenging Terrains
}

\author{Jimin Song$^{1}$, Yongsik Jin$^{2}$ and Sang Jun Lee$^{1}$
\thanks{$^{1}$Jimin Song and Sang Jun Lee are with the Division of Electronic Engineering, Jeonbuk National University (JBNU), Jeonju 54896, South Korea {\tt\small jimin\_song@jbnu.ac.kr; sj.lee@jbnu.ac.kr}}
\thanks{$^{2}$Yongsik Jin is with  the Division of Intelligent Robots, Daegu Gyeongbuk Institute of Science and Technology (DGIST), Daegu 42988, South Korea {\tt\small yongsik@dgist.ac.kr}}
\thanks{This work has been submitted to the IEEE for possible publication. Copyright may be transferred without notice, after which this version may no longer be accessible.}
}

\begin{document}

\maketitle
\thispagestyle{plain}
\pagestyle{plain}

\begin{abstract}

Legged robots require accurate perception of both their internal states and surrounding environments to traverse challenging terrains.
Recent end-to-end perceptive locomotion approaches leverage world models to encode high-dimensional visual observations into compact latent representations.
However, these latent representations are incorporated into the policy input without an explicit estimate of perceptual reliability, which may degrade locomotion performance under ambiguous or temporally inconsistent depth observations.
In this work, we propose Uncertainty-Aware World Model-based Perception (UA-WMP), which incorporates perceptual reliability into world-model representation and temporal aggregation.
A spatial depth uncertainty representation and posterior--prior latent disagreement are incorporated into the policy features, while historical recurrent states are aggregated through confidence-dependent weighting to reduce the influence of unreliable temporal information.
We further use the estimated uncertainty to compute a risk score, which is incorporated into a speed-dependent penalty during policy optimization.
Simulation experiments with a quadrupedal robot show improved performance across diverse terrains, with particularly large reductions in velocity tracking error on the challenging Tilt and Crawl terrains.
Evaluation in simulation environments reconstructed from real-world scenes using 3D Gaussian Splatting further shows higher average locomotion performance than the state-of-the-art baseline.
Further analysis of the relationships among estimated uncertainty, depth prediction error, and velocity tracking error indicates that the uncertainty estimate reflects perceptual reliability relevant to locomotion performance.

\end{abstract}

\section{Introduction}

Legged robots provide high mobility in terrains that are difficult to traverse with conventional wheeled platforms~\cite{lee2020learning}.
Their ability to overcome obstacles, traverse discontinuous surfaces, and maintain stability under varying terrain conditions makes them well suited for operation in unstructured environments, including industrial inspection, disaster response, exploration, and outdoor autonomy.
Recent advances in reinforcement learning (RL) have further enhanced quadrupedal locomotion by enabling complex control policies to be learned through large-scale interaction with simulated environments.
However, reliable locomotion over challenging terrains requires accurate environmental perception in addition to robust control.

Proprioceptive policies enable dynamic locomotion by exploiting joint states, inertial measurements, and command information.
However, proprioceptive observations do not directly capture terrain geometry prior to physical interaction.
To address this limitation, perceptive locomotion methods incorporate exteroceptive observations such as elevation maps~\cite{miki2022learning}, and depth images~\cite{cheng2024extreme}.
One representative approach is privileged learning, in which a teacher policy is trained using simulation-only terrain information and its behavior is subsequently transferred to a deployable student policy based on visual observations.
Although this teacher--student framework has achieved strong locomotion performance, the student remains dependent on the behavioral capability of the privileged teacher.
Consequently, the teacher not only constrains the quality of the transferred policy, but also limits its applicability to terrain configurations that the teacher itself can successfully traverse~\cite{cheng2024extreme}.

\begin{figure}[t]
\centering
\includegraphics[width=\linewidth]{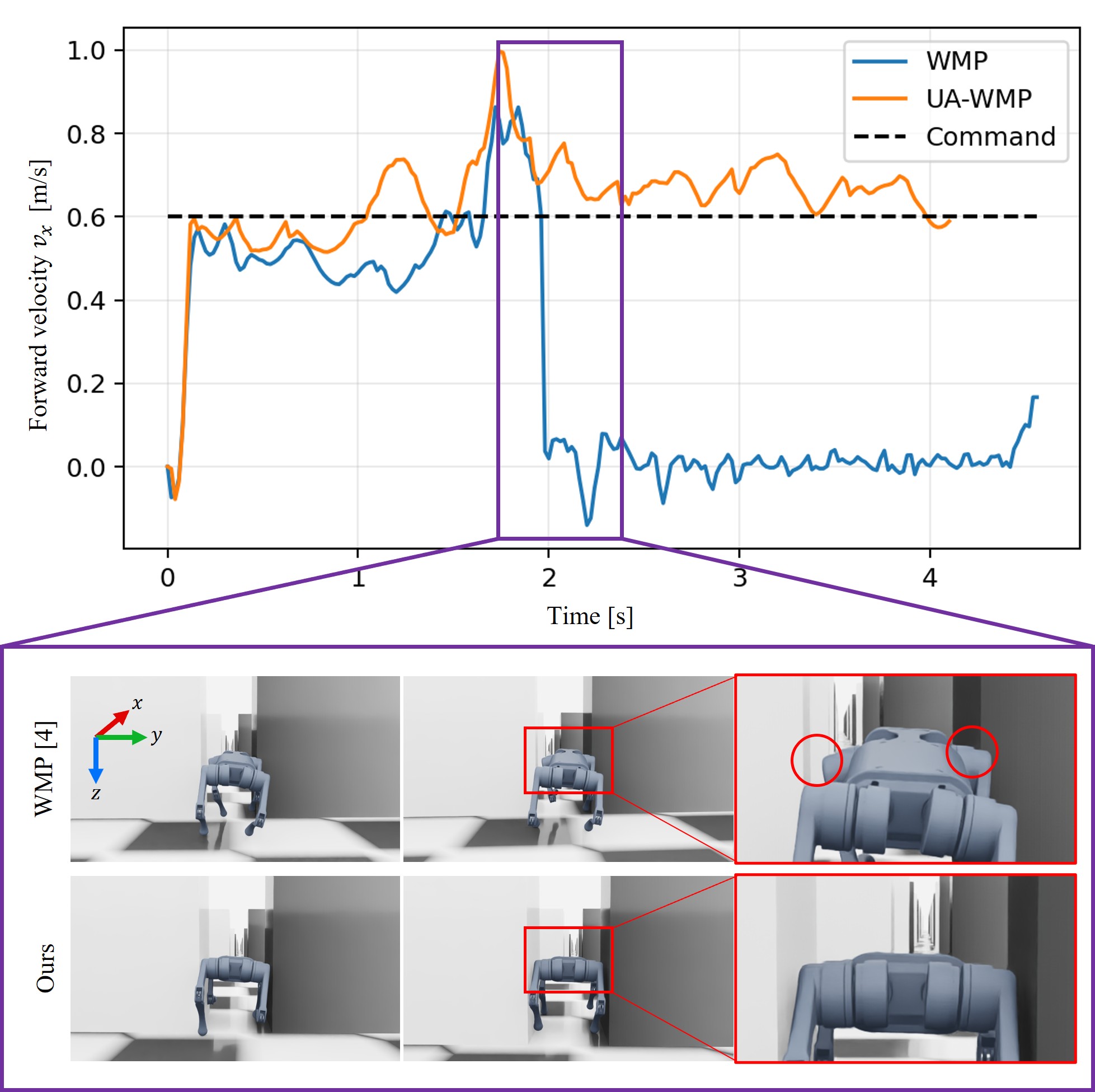}
\caption{Comparison of locomotion success and velocity tracking on the Tilt terrain.
WMP~\cite{lai2025world} fails in the illustrated narrow-passage case, whereas the proposed method maintains forward motion and command tracking.
}
\label{fig0}
\end{figure}

To alleviate the dependence on privileged teacher supervision, Lai et al.~\cite{lai2025world} introduce World Model-based Perception (WMP), which jointly learns a world model and locomotion policy from proprioceptive and visual observations.
The world model encodes sequential high-dimensional observations into a compact recurrent representation, thereby avoiding direct policy distillation from privileged terrain representations.
This design is particularly relevant to terrain configurations where scandot-based representations are insufficient, including Tilt, which requires precise boundary information, and Crawl, which involves off-ground obstacles.
The underlying Recurrent State-Space Model (RSSM)~\cite{hafner2019learning} represents temporal dynamics using a deterministic recurrent state together with posterior and prior stochastic states, while the posterior--prior KL divergence regularizes latent-state prediction during world-model learning.
The resulting recurrent representation provides temporal context to the policy and contributes to the locomotion performance reported across challenging terrains, including gap, tilt, and crawl.

Despite these advantages, WMP does not explicitly estimate perceptual reliability within the learned world-model representation.
Posterior--prior disagreement is primarily used as a regularization signal during world-model training, while the reliability of the visual prediction is not directly represented in the policy input.
The practical consequence of this limitation is illustrated in Fig.~\ref{fig0}.
Under the same Tilt configuration, WMP loses forward motion while progressing through the narrow passage, whereas the proposed method maintains velocity tracking and completes the corresponding terrain section.
This contrast motivates the explicit integration of perceptual reliability into both the world-model representation and policy learning.
Accordingly, our method estimates spatial uncertainty from the predicted depth and incorporates this information together with latent predictive disagreement and temporal context into the policy representation.
Predictive uncertainty enables perceptual reliability to be estimated through observation-dependent variance or distributional disagreement~\cite{kendall2017uncertainties}.
Recent studies have also investigated risk-sensitive reinforcement learning for locomotion under uncertainty~\cite{schneider2024learning}.
However, these methods primarily address uncertainty through return distributions or risk-sensitive value estimation rather than perceptual reliability estimated directly from a visual world model.

In this work, we propose Uncertainty-Aware World Model-based Perception (UA-WMP) for perceptive legged locomotion over challenging terrains.
UA-WMP augments the world-model representation with complementary reliability information derived from both depth prediction and latent states.
Specifically, spatial depth uncertainty is estimated from a learned confidence map, while posterior--prior KL divergence is used to represent latent predictive disagreement.
These reliability cues are incorporated with the recurrent world-model state to provide the policy with information about both the estimated environment and the confidence associated with that estimate.
To exploit temporal context without uniformly propagating unreliable information, recent recurrent states are aggregated through confidence-dependent weighting, assigning reduced influence to historical representations associated with low perceptual reliability.
In addition, a perception-conditioned risk-speed penalty modulates policy optimization according to the estimated perceptual risk and planar velocity, encouraging more conservative behavior when uncertainty and motion speed are simultaneously high.
The proposed framework is quantitatively evaluated across six terrain categories, with notable reductions in velocity tracking error on the Tilt and Crawl terrains.
We further assess its generalization to environments derived from real scenes through a real-to-simulation evaluation using 3D reconstructions of captured stair environments.

\section{Related Work}

\subsection{World Models for Robot Control}

World models learn compact predictive representations of sequential observations and actions, enabling control policies to exploit latent dynamics rather than high-dimensional sensory inputs directly.
Recurrent State-Space Models (RSSM)~\cite{hafner2019learning} represent sequential dynamics using deterministic recurrent states and stochastic latent states, thereby preserving information from previous observations in the latent representation.
Using an RSSM-based latent world model, DreamerV3~\cite{hafner2023mastering} optimizes actor--critic policies through trajectories generated in latent imagination, and subsequent variants have demonstrated scalable performance across diverse control domains.
The applicability of such latent dynamics models to physical robot control was further demonstrated by DayDreamer~\cite{wu2023daydreamer}, which learned behaviors directly on quadrupedal, manipulation, and mobile robotic platforms.

Recent studies have adapted world models more specifically to robotic policy learning.
Robotic World Model~\cite{li2025robotic} employs learned autoregressive dynamics as a neural simulator for policy optimization, allowing policies to be trained from imagined state transitions.
For visual legged locomotion, WMP~\cite{lai2025world} instead employs an RSSM~\cite{hafner2019learning} as a perceptual representation, where depth and proprioceptive observations are summarized into a recurrent state that is supplied to the locomotion policy.
The world model operates at a lower frequency than the control policy, enabling high-frequency locomotion while retaining temporal visual information.
However, WMP~\cite{lai2025world} provides the recurrent representation to the policy without an explicit estimate of the reliability of the underlying visual prediction.
This limitation motivates the integration of perceptual reliability into world-model-based locomotion.

\subsection{Uncertainty Estimation for Robot Perception and Control}

Predictive uncertainty serves as an indicator of the reliability of learned perceptual estimates.
Predictive uncertainty is typically categorized into aleatoric uncertainty, which reflects ambiguity or noise in the observations, and epistemic uncertainty, which reflects limited knowledge of the underlying data distribution~\cite{kendall2017uncertainties}.
In dense visual prediction, heteroscedastic models jointly predict the target and its input-dependent uncertainty, enabling unreliable image regions to be identified spatially.
In monocular depth estimation, Poggi et al.~\cite{poggi2020uncertainty} investigated uncertainty estimation under self-supervised learning and showed that uncertainty-aware formulations can also contribute to depth prediction accuracy.
These studies motivate the use of spatial confidence for identifying unreliable regions in predicted scene geometry.

\begin{figure*}[t]
\centering
\includegraphics[width=\textwidth]{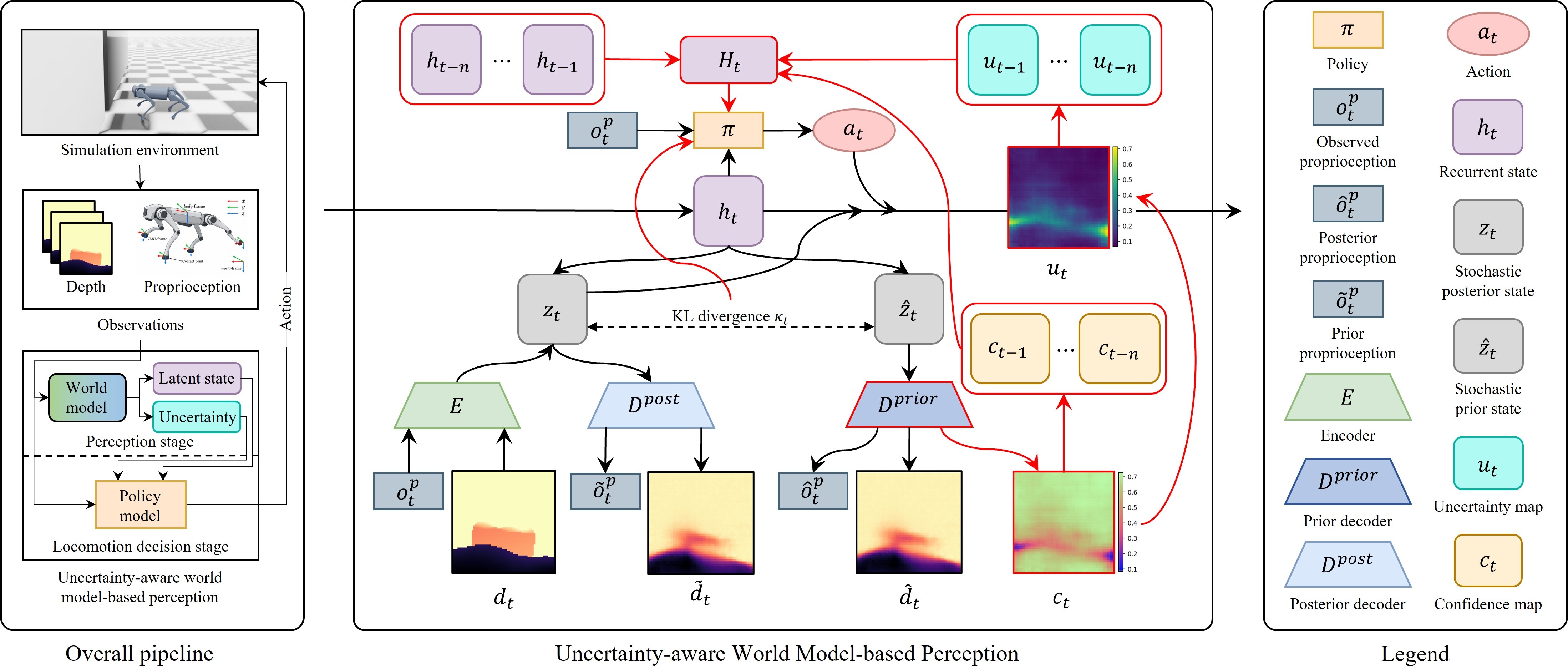}
\caption{Overview of the proposed training pipeline for uncertainty-aware world model-based perception at timestep $t$.
Components highlighted in red denote the proposed modifications to the architecture of baseline WMP~\cite{lai2025world}.
While the policy is executed at every timestep, the world model is updated only once every $k$ timesteps.
}
\label{fig1}
\end{figure*}

Uncertainty has also been incorporated into legged locomotion from a risk-sensitive control perspective.
Schneider et al.~\cite{schneider2024learning} estimate a distribution over returns and derive risk-sensitive value estimates for quadrupedal locomotion through distributional reinforcement learning.
Similarly, Shi et al.~\cite{shi2024robust} employ a distributional value function with risk distortion to optimize locomotion policies toward adverse outcomes.
More recently, uncertainty-aware robotic world models estimate epistemic uncertainty in learned dynamics and penalize unreliable imagined transitions during offline model-based policy optimization~\cite{li2025uncertainty}.
These approaches primarily associate uncertainty with return distributions or the reliability of imagined dynamics.
In contrast, the proposed method estimates perceptual reliability from the visual world model and integrates spatial uncertainty and latent predictive disagreement into the policy representation, temporal aggregation, and motion-dependent policy optimization.

\section{Method}

Fig.~\ref{fig1} presents the overall architecture of UA-WMP.
The proposed framework retains the recurrent world-model and locomotion-policy structure of WMP~\cite{lai2025world}, while incorporating perceptual reliability into the learned representation and policy optimization.
This section first introduces the problem setting and observation formulation, followed by the two main components of UA-WMP: the uncertainty-aware world model and the reliability-aware locomotion policy.

\subsection{Preliminaries}

We model perceptive legged locomotion as a partially observable Markov decision process, $\mathcal{M}=(\mathcal{S},\mathcal{O},\mathcal{A},\mathcal{T},\mathcal{R},\gamma)$.
The state $s_t \in \mathcal{S}$ represents the physical state of the robot and its surrounding environment, while the policy has access only to onboard observations.
At each timestep, the observation is defined as \((o_t^{p}, d_t)\in\mathcal{O}\), consisting of proprioceptive measurements \(o_t^{p}\), including joint and inertial information, and a depth observation \(d_t\) describing the visible scene.
The locomotion action $a_t \in \mathcal{A}$ is generated from these observations and the learned perceptual representation.
The transition function \(\mathcal{T}(s_{t+1}\mid s_t,a_t)\) describes how the robot and environment state changes from \(s_t\) to \(s_{t+1}\) in response to action \(a_t\).
In UA-WMP, this transition is determined by the simulator dynamics, in contrast to latent-imagination approaches such as DreamerV3~\cite{hafner2023mastering}, where learned latent dynamics are used to generate trajectories for policy optimization.
Instead, the world model in UA-WMP encodes temporal information from sequential observations and executed actions into a compact latent representation for the locomotion policy.
The reward function $\mathcal{R}$ evaluates locomotion behavior, including an additional perceptual risk term, while the discount factor $\gamma$ determines the contribution of future rewards to the policy objective function.

\subsection{Uncertainty-Aware World Model Learning}

The world model adopts a Recurrent State-Space Model (RSSM)~\cite{hafner2019learning}, which combines deterministic recurrent dynamics with stochastic latent representations to model temporal information from sequential observations.
It consists of a deterministic recurrent state $h_t$, an observation-conditioned posterior state $z_t$, and a predictive prior state $\hat{z}_t$, which jointly support observation reconstruction and prediction.
Accordingly, the world model can be mathematically formulated as follows:
\begin{equation}
\begin{aligned}
\mathrm{Recurrent\ model:}\quad
& h_t = f_{\phi}(h_{t-k}, z_{t-k}, a_{t-k:t-1}), \\[2pt]
\mathrm{Posterior:}\quad
& z_t \sim q_{\phi}(z_t \mid h_t, o_t), \\[2pt]
\mathrm{Prior:}\quad
& \hat{z}_t \sim p_{\phi}(\hat{z}_t \mid h_t), \\[2pt]
\mathrm{Reconstruction:}\quad
& \tilde{o}_t = g_{\phi}(h_t, z_t), \\[2pt]
\mathrm{Prediction:}\quad
& (\hat{o}_t, c_t) = g_{\phi}^{p}(h_t, \hat{z}_t).
\end{aligned}
\label{eq:rssm}
\end{equation}
Here, $k$ denotes the interval between consecutive world-model updates and $f_{\phi}$ denotes the deterministic recurrent model that updates the temporal state from the previous latent state and executed actions.
The posterior distribution $q_{\phi}$ infers $z_t$ conditioned on the current observation and recurrent state, whereas the prior distribution $p_{\phi}$ predicts $\hat{z}_t$ from the recurrent state alone.
The functions $g_{\phi}$ and $g_{\phi}^{p}$ denote observation-space mappings from the posterior and prior latent representations, respectively, with $g_{\phi}^{p}$ additionally estimating the confidence associated with the predicted observation.

In the implemented architecture, depth and proprioceptive observations are processed by separate feature extractors.
The depth image is encoded using a convolutional neural network (CNN), whereas the proprioceptive observation is embedded using a multilayer perceptron (MLP).
The encoded observation features are combined with the recurrent state $h_t$ to parameterize the posterior distribution.
The deterministic recurrent model $f_{\phi}$ is implemented using a gated recurrent unit~\cite{chung2014empirical}, while the posterior and prior distribution parameters are parameterize by MLPs.
For observation reconstruction and prediction, the decoder modules combine MLP-based latent processing with convolutional decoding of the spatial depth representation.
The prior branch additionally includes a confidence head conditioned on $h_t$ and $\hat{z}_t$, producing a pixel-wise confidence map associated with the predicted depth.
The confidence head consists of four transposed-convolutional blocks: the first three apply transposed convolution, layer normalization, and sigmoid linear unit (SiLU) activation, while the final block applies transposed convolution followed by a sigmoid function.
Given the deterministic recurrent state $h_t$ and predictive latent state $\hat{z}_t$, the confidence estimation is expressed as
\begin{equation}
\begin{aligned}[c]
x_t^{0} &= \operatorname{concat}(h_t,\hat{z}_t), \\[2pt]
x_t^{l} &= \operatorname{SiLU}\left(\operatorname{LN}\left(\operatorname{ConvT}^{l}\left(x_t^{l-1}\right)\right)\right),\qquad l\in\{1,2,3\}, \\[2pt]
c_t &= \operatorname{sigmoid}\left(\operatorname{ConvT}^{4}\left(x_t^{3}\right)\right),\qquad c_t \in (0,1)^{64\times64}.
\end{aligned}
\label{eq:confidence_map}
\end{equation}
where $\operatorname{ConvT}^l$ denotes the $l$-th transposed convolution layer and $\operatorname{LN}$ denotes layer normalization.
The resulting map $c_t$ represents the spatial confidence associated with the prior depth prediction.

The objective function for world-model consists of three terms: observation reconstruction, posterior--prior regularization, and uncertainty estimation.
The first two terms correspond to the baseline objective function~\cite{lai2025world}, which jointly optimizes observation reconstruction and posterior--prior KL regularization:
\begin{equation}
\begin{aligned}[c]
\mathcal{L}_{\mathrm{base}}(\phi) &= \mathbb{E}_{q_{\phi}}\Bigg[\sum_{t}\Big(-\log p_{\phi}(o_t \mid z_t,h_t)\\[-1pt]
&\quad+\beta D_{\mathrm{KL}}\Big[q_{\phi}(z_t \mid h_t,o_t)\Vert p_{\phi}(z_t \mid h_t)\Big]\Big)\Bigg].
\end{aligned}
\label{eq:wm_loss}
\end{equation}
where the reconstruction term encourages the latent representation to preserve the observed proprioceptive and visual information, while the KL term aligns the observation-conditioned posterior with the predictive prior~\cite{lai2025world}.

To learn spatial reliability without explicit uncertainty annotations, the predicted confidence map is converted into a spatial uncertainty map and a bounded predictive standard deviation:
\begin{equation}
\begin{aligned}
u_t^{i} = 1-c_t^{i},
\qquad
i=1,\ldots,N,\\
\quad \sigma^i_t =\sigma_{\min}+u^i_t\left(\sigma_{\max}-\sigma_{\min}\right),
\end{aligned}
\label{eq:spatial_uncertainty}
\end{equation}
Here, \(c_t^{i}\) and \(u_t^{i}\) denote the confidence and uncertainty at pixel \(i\), respectively, with \(N=64\times64\) denoting the total number of depth pixels.
The predictive standard deviation is bounded by \(\sigma_{\min}\) and \(\sigma_{\max}\).
Inspired by heteroscedastic uncertainty modeling in~\cite{li2025uncertainty}, the confidence head is optimized using a Gaussian
negative log-likelihood defined over the prior depth prediction:
\begin{equation}
\mathcal{L}_{\mathrm{unc}}
=
\frac{1}{2N}
\sum_{i=1}^{N}
\left[
\left(
\frac{
d_t^{i}-\hat{d}_t^{i}
}{
\sigma_t^{i}
}
\right)^2
+
\log
(\sigma_t^{i})^2
\right].
\label{eq:uncertainty_loss}
\end{equation}
The normalized residual term scales the depth error by the predicted variance, while the log-variance term penalizes excessive variance.
The total objective function of world-model training is then defined as
\begin{equation}
\mathcal{L}_{\mathrm{total}}
=
\mathcal{L}_{\mathrm{base}}
+
\lambda_{\mathrm{unc}}\mathcal{L}_{\mathrm{unc}},
\label{eq:ua_world_model_loss}
\end{equation}
Accordingly, the confidence head is optimized solely through the world-model objective function, independently of the policy reward.
The resulting uncertainty estimate is subsequently utilized as reliability information during policy learning.

\subsection{Reliability-Aware Policy Learning}

The locomotion policy is trained using Proximal Policy Optimization (PPO)~\cite{schulman2017proximal} with an asymmetric actor--critic structure~\cite{pinto2017asymmetric}.
During training, the actor receives deployable observations, whereas the critic additionally uses privileged simulator states for value estimation.
Unlike privileged teacher--student approaches~\cite{cheng2024extreme}, in which privileged terrain information directly conditions teacher policy learning, the privileged states in our framework are restricted to critic-based value estimation and do not directly condition the actor.
Consequently, the actor is optimized and executed using deployable observations together with the learned world-model representation. 

To augment the current recurrent state $h_t$ with perceptual reliability and temporal context, the actor input incorporates three additional components: spatial depth uncertainty, posterior--prior latent disagreement, and reliability-weighted recurrent history.
The spatial uncertainty map $u_t$ is downsampled from $64\times64$ to $8\times8$ using bilinear interpolation and flattened into a 64-dimensional vector $u_t^{s}$, retaining the coarse spatial distribution of predictive uncertainty.
The posterior--prior KL divergence is additionally transformed into a normalized latent disagreement indicator as
\begin{equation}
\delta_t
=
\operatorname{clip}
\left(
\frac{\log(1+\kappa_t)}
{\log(1+s_{\mathrm{KL}})},
0,1
\right),
\label{eq:kl_disagreement}
\end{equation}
where $\kappa_t$ denotes the posterior--prior KL divergence term in Eq.~\eqref{eq:wm_loss}, and $s_{\mathrm{KL}}$ determines the normalization range.
For temporal context, UA-WMP maintains a fixed-length history of preceding deterministic recurrent states and their corresponding depth-reliability weights.
At each world-model update, the recurrent state and its reliability weight are stored separately without modifying the recurrent state itself.
The reliability weight is obtained by spatially averaging the corresponding confidence map, and the stored recurrent states are aggregated as
\begin{equation}
\begin{aligned}[c]
\alpha_{t-j}
&=
\frac{1}{N}
\sum_{i=1}^{N}
c_{t-j}^{i},
\qquad
m_t
&=
\frac{
\displaystyle\sum_{j=1}^{K-1}
\alpha_{t-j}h_{t-j}
}{
\displaystyle\sum_{j=1}^{K-1}
\alpha_{t-j}
+\epsilon
},
\end{aligned}
\label{eq:gated_history}
\end{equation}
where $K$ denotes the recurrent history length and $\epsilon$ is a small constant for numerical stability.
Recurrent states associated with higher depth confidence receive larger weights in $m_t$, thereby reducing the contribution of less reliable temporal information.
The aggregated memory $m_t\in\mathbb{R}^{512}$ is subsequently compressed using adaptive average pooling to obtain the 32-dimensional recurrent-history representation
\begin{equation}
H_t = P_{32}(m_t),
\qquad
H_t\in\mathbb{R}^{32},
\label{eq:history_representation}
\end{equation}
where $P_{32}(\cdot)$ denotes adaptive average pooling to 32 dimensions.
The three components are concatenated with the current recurrent state $h_t$ to construct the reliability-aware world-model representation:
\begin{equation}
\xi_t
=
\left[
h_t;
u_t^{s};
\delta_t;
H_t
\right],
\label{eq:policy_representation}
\end{equation}
where $[\cdot;\cdot]$ denotes feature concatenation.
Here, $H_t$ represents the reliability-weighted temporal context obtained from the preceding recurrent states.

The actor, which represents the locomotion policy, is conditioned on the current proprioceptive observation \(o_t^p\) and \(\xi_t\) to determine the locomotion action.
The world-model representation is detached from the PPO~\cite{schulman2017proximal} computation graph, preventing gradients from policy optimization from propagating to the world-model uncertainty estimator.
The baseline locomotion objective function follows the reward structure of WMP~\cite{lai2025world}, which combines task-oriented locomotion rewards with an Adversarial Motion Priors (AMP) motion reward~\cite{escontrela2022adversarial}.
The task reward includes linear- and angular-velocity tracking terms together with the remaining locomotion rewards and penalties, and is constrained to be non-negative before being combined with the motion-style reward.
Accordingly, we denote the baseline reward as
\begin{equation}
\begin{aligned}
r_t^{\mathrm{task}}
&=
\max\left(
0,\,
\sum_j \lambda_j r_{t,j}^{\mathrm{task}}
\right),
\\
r_t^{\mathrm{base}}
&=
r_t^{\mathrm{task}}
+
\lambda_{\mathrm{AMP}} r_t^{\mathrm{AMP}},
\end{aligned}
\label{eq:base_reward}
\end{equation}
Here, \(r_{t,j}^{\mathrm{task}}\) denotes the individual task reward and penalty terms adopted from WMP~\cite{lai2025world}, including linear- and angular-velocity tracking, while \(r_t^{\mathrm{AMP}}\) denotes the AMP motion reward~\cite{escontrela2022adversarial}.
In the implementation, the effective coefficient is $\lambda_{\mathrm{AMP}}=0.01$ per control step.

To account for perceptual reliability during policy learning, we augment $r_t^{\mathrm{base}}$ with an uncertainty-dependent risk-speed penalty.
The perceptual risk score $\bar u_t$ is defined as the spatial mean of the uncertainty map $u_t$ over all $N$ depth pixels.
The final reward is then defined as
\begin{equation}
r_t^{\mathrm{total}}
=
r_t^{\mathrm{base}}
-
\lambda_{\mathrm{risk}}
\bar u_t
\left\|
v_t^{xy}
\right\|_2,
\label{eq:risk_speed_reward}
\end{equation}
where $v_t^{xy}$ denotes the planar base velocity.
The penalty increases when high perceptual uncertainty coincides with large planar velocity, while its contribution remains limited under reliable perception.
The resulting reward $r_t^{\mathrm{total}}$ is used to compute the returns and advantage estimates for PPO~\cite{schulman2017proximal}.

\section{Experiments}
\subsection{Experimental Setup and Training Details}

\textbf{Environment and Robot Configuration.}
All experiments are conducted in Isaac Lab~\cite{mittal2025isaac} using the Unitree A1 quadruped, while retaining the locomotion task configuration of WMP~\cite{lai2025world}.
Training is parallelized over 4,096 simulated robots across six terrain types: Slope, Stair, Gap, Climb, Tilt, and Crawl.
The locomotion policy operates at 50~Hz, whereas depth perception and world-model updates are performed every five control steps using
$64\times64$ egocentric depth observations.
The actor receives a 45-dimensional proprioceptive observation together with the world-model representation and outputs a 12-dimensional joint-position action, while the critic additionally uses privileged simulator states during training.
Unless otherwise specified, the terrain curriculum, observation and action definitions, physical randomization, visual latency, and low-level control settings follow WMP~\cite{lai2025world}.

\begin{table*}[t]
    \centering
    \caption{Terrain-wise quantitative comparison.
    Results are reported as mean $\pm$ standard deviation.
    The average is computed over all six terrains and is reported only for methods evaluated on all terrains.
    Higher return ($\uparrow$) and lower tracking error ($\downarrow$) are better.
    Bold and underlined values indicate the best and second-best performance, respectively.}
    \label{tab:terrain_comparison}
    \setlength{\tabcolsep}{2pt}
    \renewcommand{\arraystretch}{1.1}
    \begin{tabular}{@{}l|l|cccccc|c@{}}
        \toprule
        Metric
        & Method
        & Slope
        & Stairs
        & Gap
        & Climb
        & Tilt
        & Crawl
        & Mean \\
        \midrule

        \multirow{4}{*}{Return $\uparrow$}
        & Teacher~\cite{cheng2024extreme}
        & $36.70 \pm 1.79$
        & $35.07 \pm 0.68$
        & \underline{$32.80 \pm 7.06$}
        & \underline{$35.32 \pm 3.33$}
        & --
        & --
        & -- \\

        & Student~\cite{cheng2024extreme}
        & $36.31 \pm 1.35$
        & $34.93 \pm 1.32$
        & $27.07 \pm 12.38$
        & $33.42 \pm 5.66$
        & --
        & --
        & -- \\

        & WMP~\cite{lai2025world}
        & \underline{$37.55 \pm 2.45$}
        & \underline{$36.67 \pm 1.56$}
        & $25.89 \pm 12.13$
        & $35.29 \pm 4.29$
        & {\bfseries\boldmath$34.99 \pm 3.55$}
        & \underline{$34.65 \pm 7.33$}
        & \underline{$34.17$} \\

        & Ours
        & {\bfseries\boldmath$37.76 \pm 1.04$}
        & {\bfseries\boldmath$37.20 \pm 1.19$}
        & {\bfseries\boldmath$33.31 \pm 8.29$}
        & {\bfseries\boldmath$35.37 \pm 5.28$}
        & \underline{$31.30 \pm 8.48$}
        & {\bfseries\boldmath$36.82 \pm 4.78$}
        & {\bfseries\boldmath$35.29$} \\

        \midrule

        \multirow{4}{*}{\shortstack{Tracking\\Error $\downarrow$}}
        & Teacher~\cite{cheng2024extreme}
        & $0.007 \pm 0.010$
        & $0.012 \pm 0.005$
        & $0.23 \pm 0.21$
        & $0.09 \pm 0.07$
        & --
        & --
        & -- \\

        & Student~\cite{cheng2024extreme}
        & $0.008 \pm 0.004$
        & $0.015 \pm 0.006$
        & $0.35 \pm 0.28$
        & $0.16 \pm 0.07$
        & --
        & --
        & -- \\

        & WMP~\cite{lai2025world}
        & {\bfseries\boldmath$0.002 \pm 0.004$}
        & {\bfseries\boldmath$0.004 \pm 0.003$}
        & {\bfseries\boldmath$0.071 \pm 0.063$}
        & {\bfseries\boldmath$0.023 \pm 0.022$}
        & \underline{$0.114 \pm 0.066$}
        & \underline{$0.048 \pm 0.068$}
        & \underline{$0.044$} \\

        & Ours
        & \underline{$0.003 \pm 0.003$}
        & {\bfseries\boldmath$0.004 \pm 0.002$}
        & \underline{$0.107 \pm 0.062$}
        & \underline{$0.032 \pm 0.030$}
        & {\bfseries\boldmath$0.020 \pm 0.016$}
        & {\bfseries\boldmath$0.005 \pm 0.004$}
        & {\bfseries\boldmath$0.029$} \\

        \bottomrule
    \end{tabular}%
\end{table*}

\begin{figure*}[t]
\centering
\includegraphics[width=\textwidth]{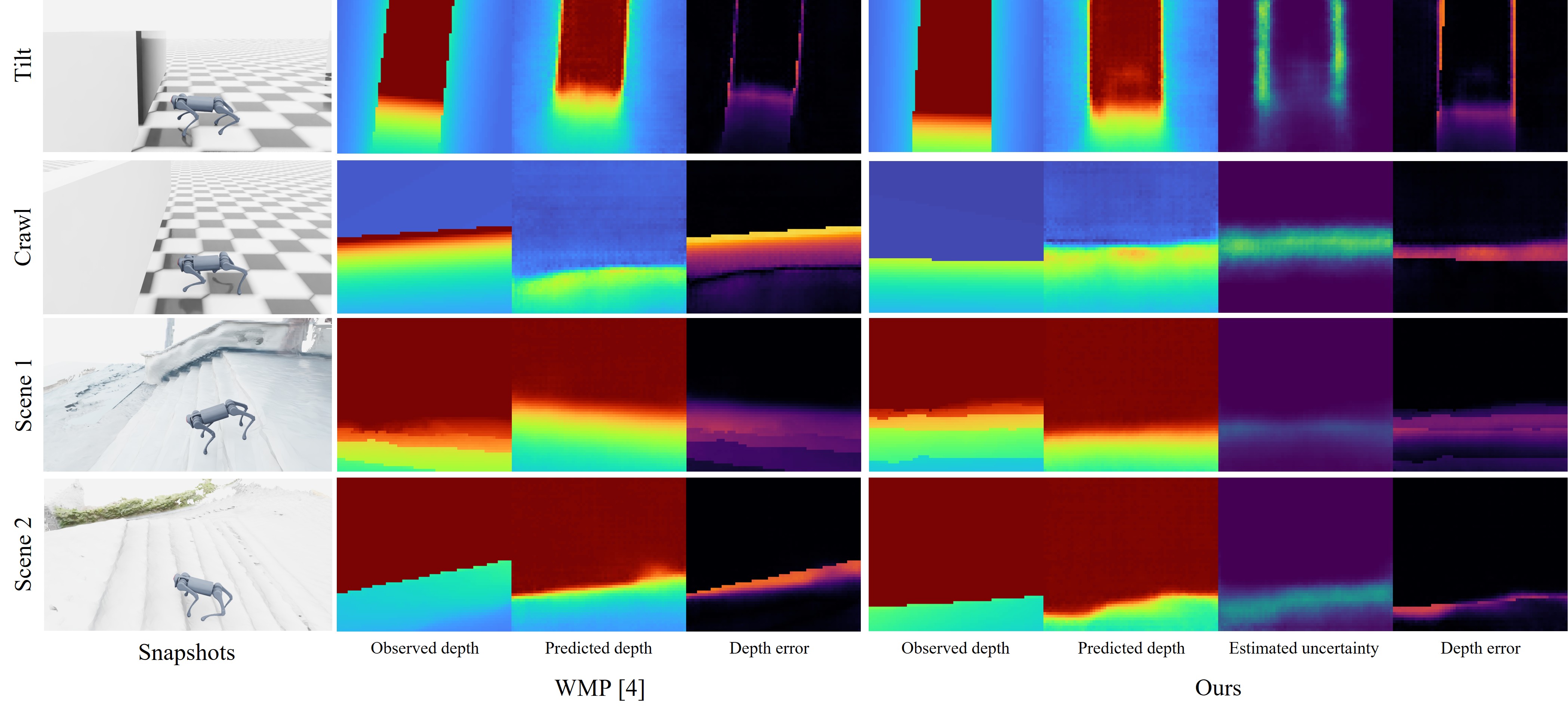}
\caption{Qualitative comparison of prior depth prediction and uncertainty estimation.
In the depth maps, blue and red denote near and far regions, respectively, while purple and yellow in the absolute error maps indicate low and high prediction errors, respectively.
The proposed method produces spatial uncertainty estimates that tend to increase in regions with larger depth prediction errors.
}
\label{fig2}
\end{figure*}

\textbf{Training Configuration.}
The training protocol retains the optimization settings of WMP~\cite{lai2025world}, with additional hyperparameters introduced for
uncertainty estimation, temporal aggregation, and the risk-aware reward function.
For UA-WMP, the recurrent history length is set to $H=4$, and the aggregated history representation is compressed to 32 dimensions.
The predictive standard deviation is bounded by $\sigma_{\min}=0.03$ and $\sigma_{\max}=0.5$, while the normalization scale for posterior--prior disagreement is set to $s_{\mathrm{KL}}=10$.
The uncertainty loss is weighted by $\lambda_{\mathrm{unc}}=1.0$, and the risk-speed penalty coefficient is set to $\lambda_{\mathrm{risk}}=5\times10^{-4}$.

\textbf{Evaluation Protocol.}
Baseline algorithm~\cite{lai2025world} and our method are evaluated using the checkpoint obtained at training iteration 10,000.
Evaluation is conducted using 100 trajectories for each terrain, with uniformly sampled difficulty levels.
Quantitative evaluation is based on episodic return and planar velocity tracking error.
Episodic return denotes the cumulative reward over an episode, whereas tracking error is defined as the mean squared deviation between commanded and measured planar velocities:
\begin{equation}
e_{\mathrm{track}}
=
\frac{1}{T}
\sum_{t=1}^{T}
\left\|
v_t^{xy}
-
v_t^{xy,\mathrm{cmd}}
\right\|_2^2,
\label{eq:tracking_error}
\end{equation}
where $T$ denotes the episode length.
For each terrain, the results are reported as the mean and population standard deviation over the 100 evaluation trajectories.
The terrain scaling and difficulty ranges follow those used in WMP~\cite{lai2025world}.

\subsection{Comparison in Simulation Environments}

Table~\ref{tab:terrain_comparison} compares the proposed method against the Teacher and Student policies from Cheng et al.~\cite{cheng2024extreme} and the WMP baseline across the six terrain categories introduced in WMP~\cite{lai2025world}.
The Teacher serves as an oracle policy trained with privileged terrain information, whereas the Student is a vision-based policy trained to imitate the Teacher using depth observations.
On Slope and Stair, the world-model-based policies exhibit superior performance to the Teacher and Student baselines~\cite{cheng2024extreme} in both episodic return and velocity tracking accuracy.
In contrast, the more demanding Gap and Climb terrains require larger and more dynamic body motions, for which WMP~\cite{lai2025world} yields lower episodic returns than the privileged Teacher.
It should be noted that WMP is evaluated after 10,000 training iterations, which is substantially shorter than the 100,000 iterations adopted in its original training protocol~\cite{lai2025world}; thus, the baseline may not have reached its fully converged performance.
Despite the reduced 10,000-iteration budget used for world model-based methods, UA-WMP attains episodic returns numerically above the reported Teacher results on both Gap and Climb.
These results indicate that the proposed reliability-aware formulation maintains competitive performance under a limited training, including on terrains requiring more dynamic locomotion.

\begin{figure*}[t]
\centering
\includegraphics[width=\textwidth]{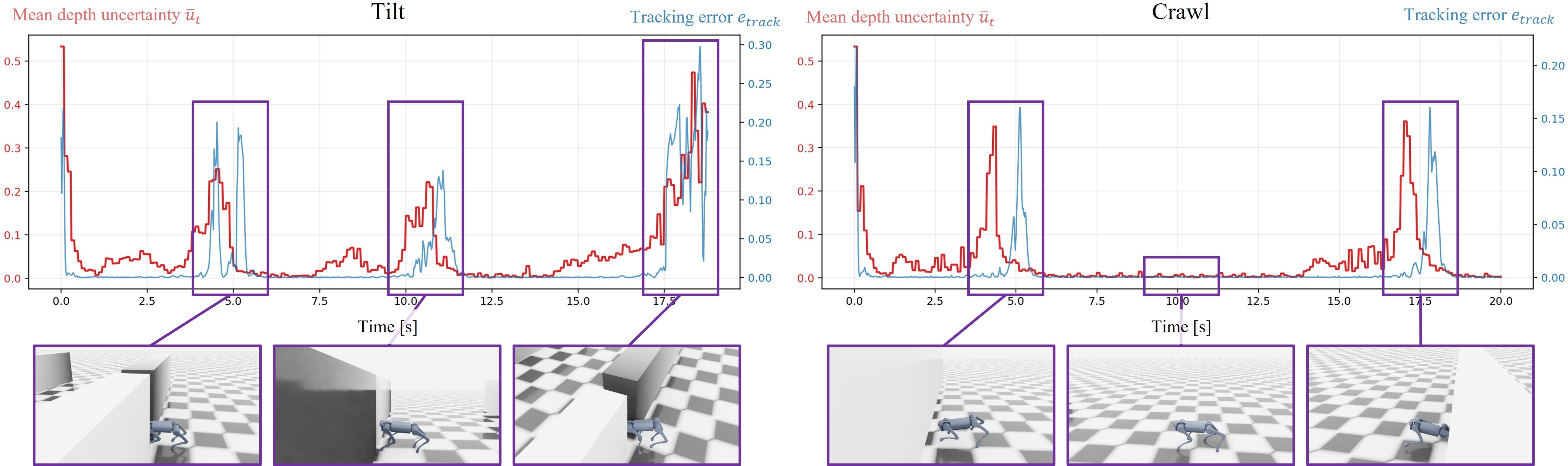}
\caption{Temporal relationship between the estimated uncertainty and velocity tracking error on challenging tilt and crawl terrains.
The red and blue curves denote the mean depth uncertainty and tracking error, respectively.
Purple boxes indicate representative intervals in which changes in perceptual uncertainty are accompanied by increased tracking error, and the corresponding snapshots illustrate the robot--terrain configurations at those time steps.
}
\label{fig3}
\end{figure*}

The largest differences are observed on the perceptually constrained Tilt and Crawl terrains.
On Tilt, the proposed method markedly reduces the velocity tracking error relative to WMP~\cite{lai2025world}, despite a lower episodic return.
Since the episodic return incorporates motion-style and other locomotion terms in addition to command tracking, the two metrics need not exhibit identical trends.
On Crawl, the proposed method improves both episodic return and tracking accuracy, suggesting that the additional reliability information is particularly useful when locomotion depends on accurate perception of low-clearance geometry.
Across all six terrains, the proposed method yields a higher mean episodic return and a lower mean tracking error than WMP~\cite{lai2025world}, while the improvements are primarily concentrated in the more perceptually demanding terrain configurations.

Fig.~\ref{fig2} presents qualitative results on Tilt and Crawl, which are challenging terrain configurations for which the privileged Teacher--Student baselines~\cite{cheng2024extreme} are not applicable due to limitations of their terrain representation.
Although WMP~\cite{lai2025world} achieves locomotion on these terrains, its prior depth prediction exhibits substantial errors near terrain boundaries and low-clearance structures.
In contrast, the proposed model produces higher uncertainty in regions with larger depth-prediction errors, indicating correspondence between the estimated uncertainty and spatial prediction reliability.
The proposed model also yields more accurate prior depth predictions under similar terrain configurations.
Because the recurrent state $h_t$ contributes to the prior prediction and is subsequently used by the locomotion policy, the improved depth prediction and spatially consistent uncertainty estimates suggest a more informative latent representation of the perceived terrain.

The temporal relationship between perceptual uncertainty and locomotion performance is illustrated in Fig.~\ref{fig3}.
Across both Tilt and Crawl, higher mean depth uncertainty is associated with larger velocity tracking errors, particularly in terrain configurations requiring accurate geometric perception.
The highlighted intervals correspond to configurations in which the robot approaches narrow boundaries or low-clearance structures, where visual prediction becomes less reliable.
The increase in uncertainty prior to or during these interactions indicates its utility as an early indicator of impending locomotion degradation caused by geometric constraints.
This observation supports its use both as an additional policy representation and as a modulation signal for the risk-speed penalty.

\subsection{Comparison in Real-to-Sim Environments}

\begin{figure}[t]
\centering
\includegraphics[width=\linewidth]{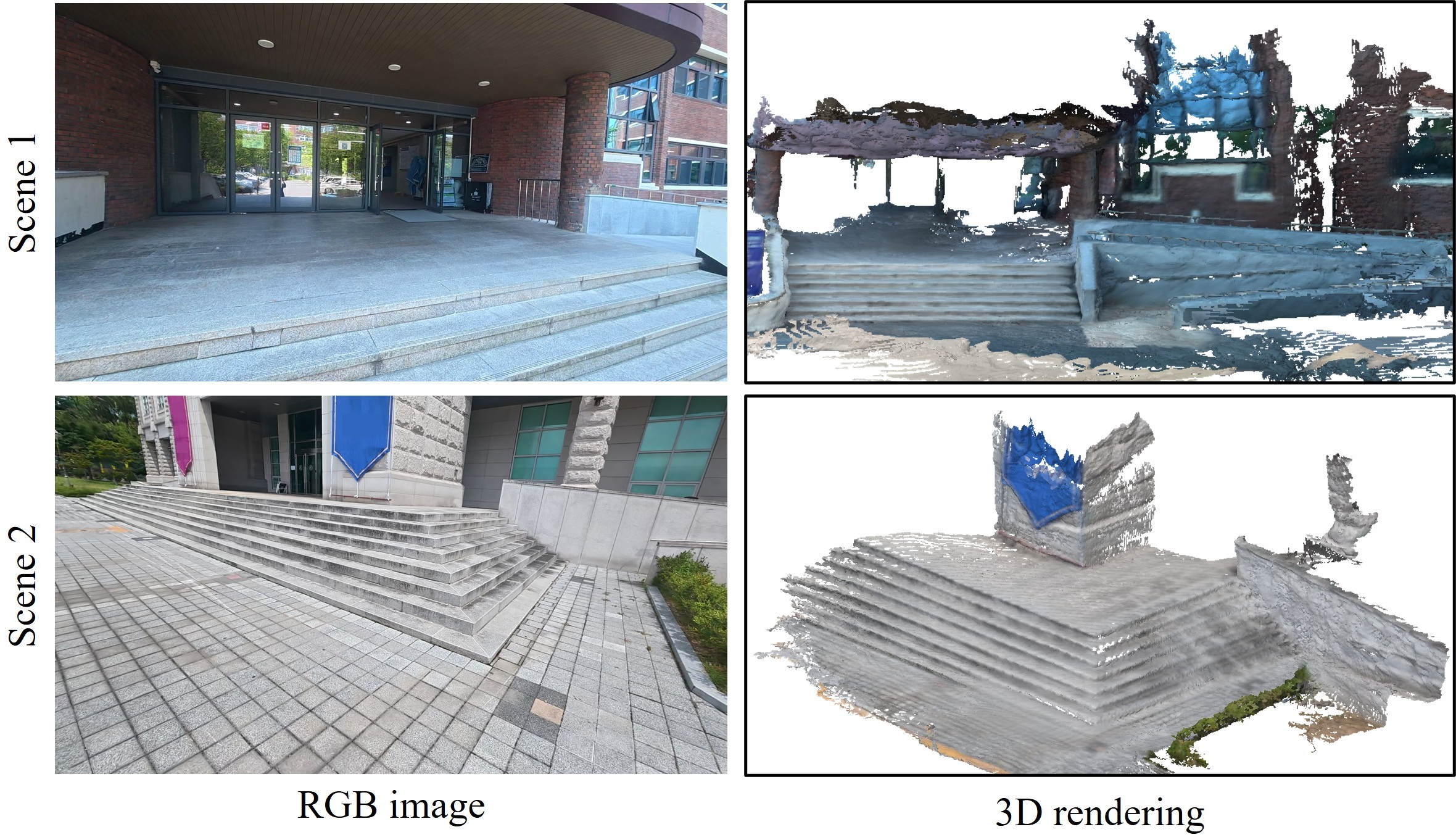}
\caption{Examples of real-to-simulation scene reconstruction using 3DGS.
}
\label{fig4}
\end{figure}

To further evaluate locomotion in environments derived from real-world observations, stair scenes captured as RGB videos are reconstructed using Structure-from-Motion (SfM) and 3D Gaussian Splatting (3DGS)~\cite{kerbl20233d}.
Camera parameters and sparse scene geometry are first estimated using COLMAP~\cite{schonberger2016structure} and subsequently used to initialize the Gaussian representation.
The 3DGS models are optimized for 30,000 iterations using a combination of L1 and SSIM~\cite{wang2004image} losses without depth supervision, with spherical harmonics of degree 3 and camera pose refinement.
Fig.~\ref{fig4} presents representative RGB observations and their corresponding 3DGS reconstructions.
The reconstructed scenes are incorporated into the simulation environment to evaluate ascending and descending locomotion under geometry obtained from real-world observations.
The Scene~1 and Scene~2 examples in Fig.~\ref{fig2} further show that the estimated uncertainty remains concentrated around regions with larger depth-prediction errors in the reconstructed environments.

Table~\ref{tab:real_to_sim_comparison} presents the quantitative results on the reconstructed stair environments.
Scene~2 contains narrower stair geometry than Scene~1 and consequently exhibits lower episodic returns and higher tracking errors for both methods, indicating the increased locomotion difficulty under reduced spatial margins.
Across all configurations, the proposed method increases the mean episodic return from 27.410 to 28.381 compared with WMP~\cite{lai2025world}.
A more pronounced improvement is observed in velocity tracking, where the mean tracking error decreases from 0.0213 to 0.0149, corresponding to an approximately 30.05\% reduction.
These results indicate that the proposed reliability-aware formulation maintains improved command-following accuracy in environments reconstructed from real visual observations, including geometrically more constrained stair configurations.

\begin{table}[t]
    \centering
    \caption{Quantitative comparison in real-world-reconstructed environments using 3D Gaussian Splatting. Higher return ($\uparrow$) and lower tracking error ($\downarrow$) are better.}
    \label{tab:real_to_sim_comparison}
    \setlength{\tabcolsep}{4pt}
    \renewcommand{\arraystretch}{1.1}
    \begin{tabular}{llccccc}
        \toprule
        \multirow{2}{*}{Metric}
        & \multirow{2}{*}{Method}
        & \multicolumn{2}{c}{Scene 1}
        & \multicolumn{2}{c}{Scene 2}
        & \multirow{2}{*}{Mean} \\
        \cmidrule(lr){3-4}
        \cmidrule(lr){5-6}
        & & Up & Down & Up & Down & \\
        \midrule

        \multirow{2}{*}{Return $\uparrow$}
        & WMP~\cite{lai2025world}
        & 28.247
        & 30.257
        & 25.847
        & 25.289
        & 27.410 \\

        & Ours
        & 35.099
        & 27.400
        & 24.571
        & 26.455
        & 28.381 \\

        \midrule

        \multirow{2}{*}{\shortstack{Tracking\\Error $\downarrow$}}
        & WMP~\cite{lai2025world}
        & 0.0196
        & 0.0089
        & 0.0473
        & 0.0095
        & 0.0213 \\

        & Ours
        & 0.0097
        & 0.0091
        & 0.0290
        & 0.0118
        & 0.0149 \\

        \bottomrule
    \end{tabular}%
\end{table}

\section{Conclusion}

This paper presented UA-WMP, an uncertainty-aware world-model framework for perceptive quadrupedal locomotion over challenging terrains.
The proposed method augments the recurrent world-model representation with spatial depth uncertainty, posterior--prior latent disagreement, and reliability-weighted temporal information, while an uncertainty-dependent risk-speed penalty incorporates perceptual reliability into policy optimization.
Simulation experiments on six terrain categories showed improved average locomotion performance over existing methods, with particularly large reductions in velocity tracking error on perceptually challenging Tilt and Crawl terrains.
Qualitative analysis further showed that the estimated uncertainty corresponds to regions with larger depth-prediction errors, supporting its role as a measure of spatial prediction reliability.
Evaluation in stair environments reconstructed from real-world videos using 3DGS further demonstrates that the proposed method maintains improved locomotion performance beyond the procedurally generated simulation terrains.
These results indicate that explicitly incorporating perceptual reliability into world-model representation and policy learning can improve visual locomotion under challenging geometric conditions.
Future work will investigate deployment on physical quadrupedal platforms and the adaptation of uncertainty estimation to more diverse real-world environments.

\section*{ACKNOWLEDGMENT}

This work was partly supported by the Institute of Information \& Communications Technology Planning \& Evaluation(IITP)-Innovative Human Resource Development for Local Intellectualization program grant funded by the Korea government(MSIT) (IITP-2026-RS-2024-00439292, 50\%) and the National Research Foundation of Korea(NRF) grant funded by the Korea government(MSIT) (RS-2026-25497546, 50\%).

\bibliographystyle{IEEEtran}
\bibliography{IEEEabrv,reference}

\end{document}